%% file: main.tex
\documentclass{article}
\usepackage{microtype,graphicx,subcaption,booktabs,multirow}
\usepackage{xurl}
\usepackage{hyperref}
\usepackage[preprint]{icml2027}
\usepackage{amsmath,amssymb}
\usepackage[skins]{tcolorbox}
\newtcolorbox{observation}{enhanced,colback=gray!10,colframe=black,
  boxrule=0.5pt,arc=1mm,left=4pt,right=4pt,top=4pt,bottom=4pt,drop fuzzy shadow}
\input{method}\icmltitlerunning{\method{}: A Block Diffusion Drafter with Block-Shared Sparse Attention}
\newcommand{\figref}[1]{Figure~\ref{#1}}
\newcommand{\resultpair}[2]{\makebox[3.4em]{#1}\hspace{.28em}\makebox[1.8em]{#2}}
\begin{document}
\twocolumn[
\icmltitle{\method{}: A Block Diffusion Drafter with Block-Shared Sparse Attention}
\begin{icmlauthorlist}
  \icmlauthor{Nuo Shen}{nju}
  \icmlauthor{Ziyu Zhong}{nju}
  \icmlauthor{Yuhuan Zhao}{nju}
  \icmlauthor{Heran Cai}{nju}
  \icmlauthor{Zhibin Wang}{nju}
  \icmlauthor{Sheng Zhong}{nju}
  \icmlauthor{Chen Tian}{nju}
\end{icmlauthorlist}
\icmlaffiliation{nju}{State Key Laboratory for Novel Software Technology, Nanjing University, Nanjing, China}
\icmlcorrespondingauthor{Zhibin Wang}{wzbwangzhibin@gmail.com}
\icmlkeywords{speculative decoding, sparse attention, language model inference}
\vskip 0.3in
]
\printAffiliationsAndNotice{}
\raggedbottom
\input{sections/abstract}
\input{sections/introduction}
\input{sections/background}
\input{sections/overview}
\input{sections/block-shared-sparse-attention}
\input{tables/single_request}

\input{sections/intra-block-modeling}
\input{sections/implementation}
\input{sections/evaluation}
\input{sections/related-work}
\input{sections/conclusion}
\input{sections/impact-statement}
\input{sections/ai-disclosure}%

\bibliography{refs}
\bibliographystyle{icml2027}
\onecolumn
\appendix
\counterwithin{table}{section}
\renewcommand{\theHtable}{\theHsection.\arabic{table}}
\counterwithin{figure}{section}
\renewcommand{\theHfigure}{\theHsection.\arabic{figure}}
\input{sections/training-settings}
\clearpage
\input{sections/kernel-measurements}
\clearpage
\input{sections/position-reindexing}
\clearpage
\input{sections/additional-results}
\clearpage
\input{sections/sliding-window}
\end{document}

%% file: method.tex
\newcommand{\method}{DSparse}

%% file: sections/abstract.tex
\begin{abstract}
Block diffusion drafters propose several tokens in parallel, but reading the full history each round becomes expensive as contexts grow.
Dynamic sparse attention reduces these reads, yet per-position retrieval repeats the search and limits key-value reuse.
We find that draft positions can share a history selection with little loss in prediction quality.
We introduce \method{}, a block diffusion drafter with block-shared sparse attention.
Using attention weights aggregated across prediction positions, we train an indexer to select one set of history blocks per layer and key-value head.
At inference, \method{} batches retrieval across layers and reuses loaded keys and values across draft positions.
RiRoPE reindexes selected tokens to improve acceptance length, especially beyond the training prompt limit.
Across three models (4B--27B), \method{} improves aggregate acceptance length and decode throughput over DFlash2 on long-context and agentic workloads.
Throughput gains reach 17.6\% for single requests and 43.9\% at 32 concurrent requests.
\end{abstract}

%% file: sections/introduction.tex
\section{Introduction}
\begin{figure*}[t]
\centering
\includegraphics[width=\textwidth]{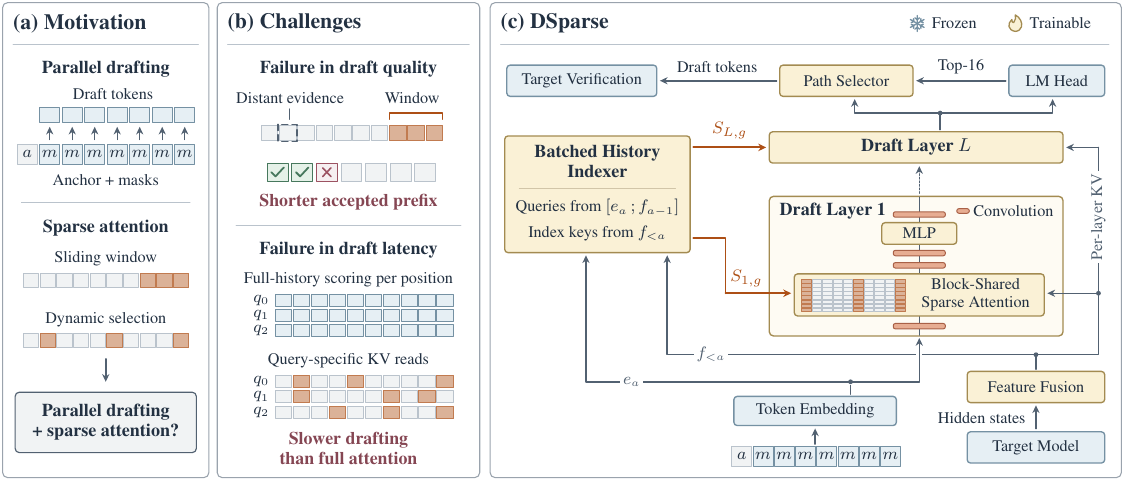}
\caption{Motivation, challenges, and architecture of \method{}.}
\label{fig:overview}
\end{figure*}

Long-context applications, particularly LLM agents, require efficient decoding over extensive interaction histories.
Speculative decoding accelerates generation by having a lightweight drafter propose several tokens for the target model to verify in one pass~\citep{speculative,specsampling}.
Block diffusion drafters such as DFlash~\citep{dflash} further parallelize the proposal step using prefix representations from the target model.
Parallel drafting reduces sequential computation, but each draft layer still reads the entire key-value (KV) history on every round under full attention.
As the context grows, these repeated KV reads become increasingly expensive~\citep{dfly2}.
This motivates combining parallel drafting with sparse attention to reduce historical KV access (Figure~\ref{fig:overview}(a)).

Combining parallel drafting with sparse attention introduces two challenges (Figure~\ref{fig:overview}(b)).
(1) \textit{Preserving draft quality under a limited KV access budget.}
A sliding window~\citep{longformer} reduces historical KV access but may exclude distant evidence needed for accurate predictions.
Even when trained with such a window, the drafter achieves a shorter acceptance length on long-context workloads than with full attention.
(2) \textit{Reducing draft latency with dynamic sparsity.}
Dynamic sparse attention~\citep{nsa,deepseek32,msa,minimaxm4} can recover evidence beyond the window by selecting relevant history for each query.
Applied directly to a parallel drafter, however, it searches the same prefix separately for each draft position.
Different selections also limit the reuse of loaded keys and values across positions, so a sparse draft pass can take longer than a dense one.

Two insights guide our design.
(1) \textit{Dynamic selection can preserve draft quality.}
Although the evidence needed to predict the next few tokens may be scattered across a long prefix, only a small fraction of the history may be relevant to the current proposal.
When we restrict a frozen DFlash drafter to the history tokens with the highest attention weights, it makes nearly as many consecutive correct predictions as with full attention.
(2) \textit{Draft positions can share a history selection.}
In a natively sparse language model, the history retrieved at each position shapes its hidden state and influences the representations cached for future predictions.
In contrast, a block diffusion drafter's intermediate hidden states serve only the current proposal, while the representations of newly committed tokens come from the target model.
Motivated by these properties, we test a shared history selection and find little degradation in prediction quality when each position independently assigns attention weights to the selected tokens.
This sharing reduces redundant retrieval and enables KV reuse across draft positions.

We introduce \method{}, a block diffusion drafter with \emph{block-shared sparse attention} (Figure~\ref{fig:overview}(c)).
Each KV head in each draft layer selects one set of history blocks for all positions in the draft block.
We train the history indexer to predict which blocks to retrieve using the attention that the prediction positions collectively assign to each block.
Sparse selection limits the number of history tokens read, but their positional distances from the draft queries can still grow with context length.
Following RiRoPE~\citep{rirope}, we assign consecutive positions to the selected history tokens while preserving their original order.

Each layer's index query uses only the anchor embedding and the preceding target feature.
Both are available at the start of the round, so we batch indexing across layers before the backbone runs.
The attention kernel then reuses each loaded KV tile across draft positions.

We evaluate \method{} on three models ranging from 4B to 27B parameters~\citep{qwen35,qwen35-9b,qwen38-27b}.
On long-context and agentic workloads, \method{} improves acceptance length and delivers up to 17.6\% higher single-request throughput than DFlash2~\citep{dflash2}.
The lead widens with concurrency on all three models, reaching 43.9\% on RULER and 43.3\% on AgentLongBench at 32 concurrent requests.

%% file: sections/background.tex
\section{Background}
\subsection{Speculative Decoding}
A drafter proposes $M$ tokens extending a confirmed prefix, and the target model verifies the proposal in one forward pass~\citep{speculative,specsampling}.
Autoregressive drafters such as the EAGLE family~\citep{eagle,eagle2,eagle3} extend each candidate path one token at a time.
Greedy verification accepts consecutive proposals that match the target's argmax.
For stochastic decoding, the verifier uses rejection sampling to preserve the target distribution.
In either case, it replaces the first rejected token or appends a bonus token if all proposals are accepted.

Let $N_{\mathrm{acc}}$ count the consecutive draft tokens accepted in a round.
Away from the generation boundary, each round advances one further token from the target, giving mean acceptance length $\tau=1+\mathbb{E}[N_{\mathrm{acc}}]$.
With mean drafting and verification times $T_{\mathrm{draft}}$ and $T_{\mathrm{verify}}$, the decode time per output token is approximately $(T_{\mathrm{draft}}+T_{\mathrm{verify}})/\tau$.

\subsection{Parallel Drafting}
DART~\citep{dart} and DFlash~\citep{dflash} reduce drafting latency by predicting multiple future positions in parallel.
In DFlash, the input block consists of the last committed token $x_a$, the \emph{anchor}, followed by $M$ mask tokens.
Each draft layer derives historical KV from fused target hidden states at $t<a$ and applies bidirectional attention within the draft block.
The target's language modeling head maps each mask's output to a token distribution.
All $M$ predictions thus have access to the same encoded history.
To model dependencies within the block, DFlash2~\citep{dflash2} scores transitions between adjacent token candidates, while DSpark~\citep{dspark} refines the parallel predictions with a sequential head.

\subsection{Sparse Attention}
In long-context decoding, the cost of dense attention per query grows linearly with the length of the KV cache~\citep{transformer}.
Sparse attention restricts the query to a subset of tokens or blocks.
A sliding window~\citep{longformer} selects recent positions by distance, whereas dynamic sparse attention selects them according to the content of the query and the history~\citep{nsa,deepseek32,msa,minimaxm4}.
Two query positions can therefore select different subsets of the same prefix.

Following \citet{msa}, we describe dynamic sparse attention in two stages.
For a query $q_j$ and historical keys and values $K,V$, an indexer selects a set of positions $S_j$, then attention operates on the selected KV:
\[
 S_j=\operatorname{Index}(q_j,K),\qquad
 o_j=\operatorname{Attn}(q_j,K[S_j],V[S_j]).
\]
Here $\operatorname{Attn}$ denotes scaled dot-product attention with a softmax over $S_j$.
In grouped-query attention (GQA)~\citep{gqa}, query heads sharing a KV head can also share an index set at each position~\citep{msa}.

\subsection{Parallel Drafting Meets Sparse Attention}
Parallel drafting proposes several tokens in one forward pass, while sparse attention reduces the amount of history each position attends to.
Intuitively, combining the two should further accelerate long-context speculative decoding.
The challenge is to shorten the draft pass while preserving acceptance length.

\begin{figure}[t]
\centering
\captionsetup[subfigure]{font=footnotesize}
\begin{subfigure}[t]{.492\columnwidth}
  \centering\includegraphics[width=\linewidth]{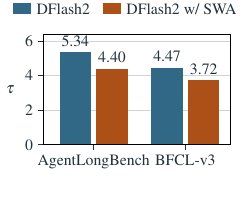}
  \caption{DFlash2 acceptance length.}
  \label{fig:challenge-quality}
\end{subfigure}\hfill
\begin{subfigure}[t]{.492\columnwidth}
  \centering\includegraphics[width=\linewidth]{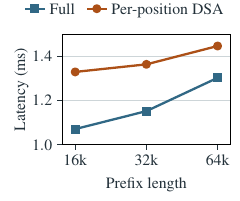}
  \caption{DFlash draft latency.}
  \label{fig:challenge-latency}
\end{subfigure}
\caption{Sliding window and dynamic sparse attention in parallel drafting.}
\end{figure}

\paragraph{Failure in draft quality.}
A simple way to limit the history read by a parallel drafter is to use a sliding window in every layer.
We train two DFlash2 drafters~\citep{dflash2} on the same data, one with full attention and one with a 2,048-token window throughout training.
The window reduces acceptance length on both workloads in Figure~\ref{fig:challenge-quality}.
On AgentLongBench~\citep{agentlongbench}, mean acceptance length falls from 5.34 to 4.40, nearly one fewer token per verification round.
Appendix~\ref{app:swa} reports the full comparison with sliding-window attention.

\paragraph{Failure in draft latency.}
Dynamic sparse attention lets each draft position retrieve relevant tokens beyond the recent window.
We adapt DeepSeek Sparse Attention (DSA)~\citep{deepseek32} to DFlash~\citep{dflash}, with each draft position independently selecting 2,048 history tokens.
This bounds the attention work per position, but the indexer still searches the full history~\citep{indexcache}.
For a prefix of length $L_{\mathrm{ctx}}$, even a batched search computes $(M+1)L_{\mathrm{ctx}}$ index scores per layer and selects the top $k$ entries separately for each of the $M+1$ draft positions.
These selections also affect how the attention kernel reads KV.
In dense drafting, queries in the same KV group traverse the same history, so a single KV tile load can serve all draft positions.
With per-position selection, fewer queries may use each loaded tile, lowering the arithmetic intensity of attention.
On one H200, a complete draft pass with per-position selection takes 24\%, 18\%, and 11\% longer than full-attention DFlash at 16k, 32k, and 64k context lengths, respectively (Figure~\ref{fig:challenge-latency}).

%% file: sections/overview.tex
\section{System Overview}
\label{sec:system-overview}

This section proposes \method{} to address the above challenges.
\method{} is a parallel drafter that retrieves a small set of history blocks for each draft block.

\begin{figure}[!t]
\centering
\includegraphics[width=.90\columnwidth]{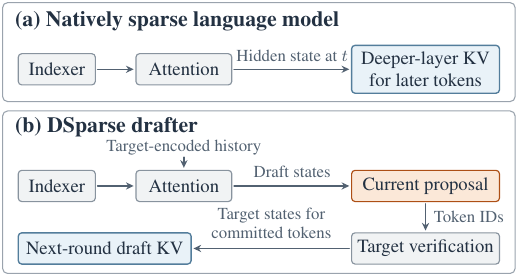}
\caption{The role of retrieval in a sparse language model and in \method{}.}
\label{fig:retrieval-roles}
\end{figure}

\begin{figure}[!b]
\centering
\includegraphics[width=\columnwidth]{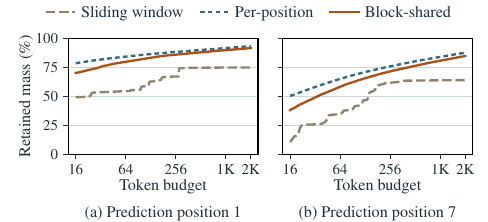}
\caption{History attention mass retained on one 64K AgentLongBench prefix, averaged over layers and KV heads.}
\label{fig:attention-mass}
\end{figure}

\begin{figure*}[t]
\centering
\includegraphics[width=\textwidth]{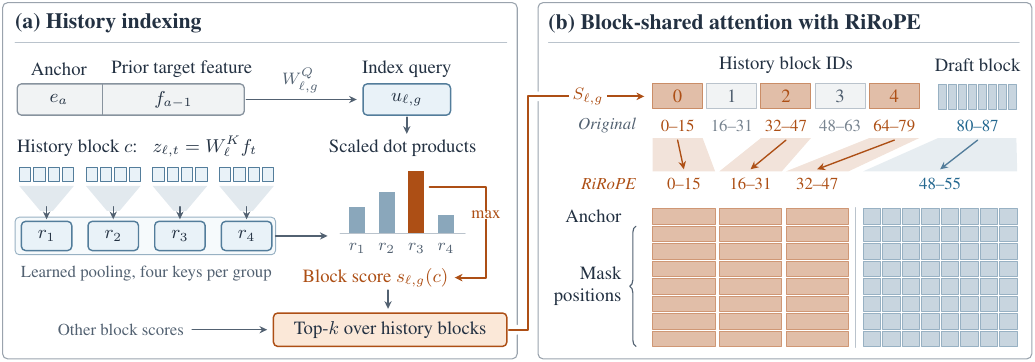}
\caption{Block-shared sparse attention in one draft layer and KV group.}
\label{fig:mechanism}
\end{figure*}

\subsection{Design Insights}
\label{sec:design-insights}

\paragraph{Insight 1: Dynamic selection can preserve draft quality.}
We rank history tokens separately at each draft position in a frozen DFlash drafter.
For each layer and KV head, we average dense attention weights over the group's query heads.
At the first and last prediction positions, dynamic selection retains more attention mass than an equal-sized sliding window (\figref{fig:attention-mass}).
We rerun DFlash with the top 2,048 tokens per position on held-out 64K AgentLongBench prefixes.
Averaging within requests and then across them, we obtain 3.681 consecutive matches to the target's greedy continuation, compared with 3.709 under full attention.

\paragraph{Insight 2: Draft positions can share a history selection.}
For a given KV head and candidate set in one layer, sharing the search across the draft block replaces $M+1$ per-position top-$k$ searches with one.
All queries in the group then read the same KV addresses, so a kernel can reuse each loaded KV tile across draft positions and increase arithmetic intensity.
Each query still computes its own attention weights over those tokens.

During both prefill and decoding in a natively sparse language model, the history a token attends to shapes its hidden state and, through that state, the keys and values that deeper layers cache for later tokens (Figure~\ref{fig:retrieval-roles}(a)).
In our drafter, the indexer chooses which target-encoded features the draft positions read to produce the current proposal.
After verification, the drafter builds the history KV for newly committed tokens from the target model's hidden states (Figure~\ref{fig:retrieval-roles}(b)).

We repeat the intervention, ranking history tokens by their average attention weight across the seven prediction positions.
All eight positions now attend to the same top 2,048 history tokens.
At both positions in \figref{fig:attention-mass}, sharing reduces the retained mass by less than three percentage points relative to per-position selection.
Across the held-out prefixes, DFlash averages 3.706 consecutive matches, within 0.004 tokens of full attention.

\subsection{Overview}
Before the draft layers run, the history indexer uses the anchor embedding and the preceding target feature to select history block IDs for each layer and KV head (Figure~\ref{fig:overview}(c)).
During attention, each layer reads the keys and values in the selected blocks and reuses them across draft positions in the same KV group (\S\ref{sec:method}).
Within the draft block, \method{} uses DFlash2's convolution to mix adjacent hidden states and its path selector to choose a token sequence for verification (\S\ref{sec:intra-block}).

%% file: sections/block-shared-sparse-attention.tex
\section{Block-Shared Sparse Attention}
\label{sec:method}

\subsection{Selecting history for a draft block}
Within each draft layer, \method{} selects one set of history blocks per KV head for all positions in the draft block (Figure~\ref{fig:mechanism}).
To make this selection, the indexer combines the anchor embedding with the fused target feature immediately preceding the anchor.

\paragraph{History indexing.}
Let $e_a=E(x_a)$ denote the anchor embedding and $f_t$ the target feature at history position $t<a$.
We form $f_t$ by concatenating the hidden states from several frozen target layers, projecting to the draft width, and applying RMS normalization.
In layer $\ell$, the retrieval query for KV group $g$ and the index key shared across groups at position $t$ are
\begin{align}
 u_{\ell,g} &= W^Q_{\ell,g}\,[e_a\,;\, f_{a-1}], &
 z_{\ell,t} &= W^K_{\ell} f_t . \label{eq:query}
\end{align}
We set $f_{a-1}$ to zero when the history is empty.

Following MSA2~\citep{minimaxm4}, we divide history into 16-token blocks and pool each block's index keys into four representatives.
A learned pooling query in each layer takes a softmax-weighted sum of each group of four consecutive keys.
For a partially visible group, we pool only the keys preceding the anchor.
Writing $r_{\ell,c,m}$ for representative $m$ of block $c$, we score the block by its best match to the query,
\begin{equation}
 s_{\ell,g}(c)=\max_m \frac{u_{\ell,g}^{\top}r_{\ell,c,m}}{\sqrt{d_I}}.
 \label{eq:score}
\end{equation}
Here $d_I$ is the index dimension.
The selected set $S_{\ell,g}$ includes the first and most recent visible blocks, with the remaining budget filled by the highest-scoring blocks.

\paragraph{Attention over the selected history.}
Each draft layer projects the target features to form its own history keys and values.
Every query in group $g$ attends to the original KV at the visible token positions $H(S_{\ell,g})$ in the selected blocks and to the entire draft block $D$, giving the attention support
\begin{equation}
 \mathcal V_{\ell,g}=H(S_{\ell,g})\,\cup\,D .
 \label{eq:visible}
\end{equation}
The query at each position $j$ and head $h$ computes its own softmax over $\mathcal V_{\ell,g}$, so two positions reading the same history tokens can assign them different weights.

\paragraph{Position reindexing.}
Sparse attention limits the number of selected history tokens, yet their distances from the draft queries can still grow with the context length.
Following RiRoPE~\citep{rirope}, we assign consecutive positions to the selected history tokens in their original order, skipping the gaps left by unselected tokens.
The draft block immediately follows the reindexed history (Figure~\ref{fig:mechanism}(b)).
We apply rotary position embeddings (RoPE)~\citep{rope} to queries and keys using these positions.

\subsection{Training the history indexer}
We supervise each KV group's shared query by aggregating attention across valid prediction positions $P$.
Let $A_{j,h,t}$ be the attention probability that head $h$ at position $j$ assigns to token $t$ in the current layer.
Group $g$ assigns history block $c$ the mass
\begin{equation}
 m_g(c)= \sum_{j\in P} w_j
       \sum_{h\in g}\sum_{t\in c,\,t<a} A_{j,h,t},
 \label{eq:vote}
\end{equation}
where $w_j=\exp\!\bigl(-(j-1)/\gamma\bigr)$ for $j=1,\ldots,M$ is the position weight used in the draft token cross-entropy~\citep{dflash}.
Earlier predictions carry more weight because acceptance stops at the first rejection.
Smaller values of $\gamma>0$ make the weights decay faster.
The softmax includes the draft block, so queries attending mainly within it contribute little to the history vote.

For a set $S$ of history blocks, let $A^S_{j,h}$ be the dense attention distribution $A_{j,h}$ restricted to $H(S)\cup D$ and renormalized.
Its total variation (TV) distance from $A_{j,h}$ equals the discarded mass, so
\begin{equation}
 \sum_{j\in P} w_j \sum_{h\in g}
 \mathrm{TV}(A_{j,h}, A^S_{j,h}) = \sum_{c\notin S} m_g(c).
 \label{eq:weighted-tv}
\end{equation}
With the first and most recent blocks fixed, filling the remaining budget in descending order of $m_g(c)$ minimizes this weighted TV distance.

\paragraph{Stage 1. Dense drafter training.}
We train the drafter to predict tokens with full attention over the visible history, leaving the indexer inactive.

\paragraph{Stage 2. Indexer warmup.}
The drafter continues training with full attention.
In each layer, we normalize its attention mass $m_g$ over all visible history blocks and minimize the forward KL divergence from this distribution to the indexer's softmax over the same blocks.
In this and the final stage, we detach both the attention target and the inputs to the indexer projections.
The KL loss updates only the index projections and pooling queries, while the token prediction loss trains the backbone and feature fusion.

\paragraph{Stage 3. Sparse joint training.}
Each KV group now reads history from the blocks its indexer selects.
We enable RiRoPE~\citep{rirope} at this stage and retain it during inference.
The same sparse forward pass supplies the attention weights for $m_g$.
For the KL loss, we normalize $m_g$ and take the softmax of the indexer scores over the selected set $S_{\ell,g}$.

\subsection{Batched History Indexing}
The retrieval queries in Eq.~\eqref{eq:query} depend only on inputs available at the start of a draft round.
Before the backbone runs, one matrix multiplication projects the anchor inputs into queries for all draft layers and KV groups.
A single kernel launch scores the cached block representatives across requests, layers, and groups.
A batched top-$k$ operation then returns a separate list of history blocks for each layer and group.

On one H200 with a single 64K-token prefix, batching all five layers cuts indexing time from 197.09 to 45.19\,$\mu$s ($4.36\times$) and total draft time from 1.34 to 1.09\,ms ($1.23\times$).
Appendix~\ref{app:index-batching} reports results at 32K and 64K.

\subsection{Block-Shared Attention Kernel}
Each GPU thread block handles one request, one KV head and one partition of its selected history.
With $H_Q$ query heads and $H_{\mathrm{KV}}$ KV heads per layer, each KV head serves $G=H_Q/H_{\mathrm{KV}}$ query heads.
The kernel packs $C$ draft positions sharing the same history blocks (\figref{fig:mechanism}(b)) into $CG$ query rows.
When $G$ alone underfills a Tensor Core tile, packing can reduce padding in both the score and value products.
Reusing each KV tile across rows increases useful FLOPs per byte of KV read.
The rows maintain independent softmax statistics but reuse the same rotated keys under RiRoPE.
For small batches, we split the history across more thread blocks and merge partial outputs via log-sum-exp, following Flash-Decoding~\citep{flashdecoding}.

On one H200 with 16 requests and 8K-token prefixes, packing eight positions per tile instead of one speeds up first-layer attention by $5.5\times$ and the complete proposal by $1.88\times$.
Appendix~\ref{app:kernel} quantifies padding and KV reuse.

%% file: tables/single_request.tex
\begin{table*}[t]
\caption{Single-request decode speedup over AR and acceptance length on long-context and agentic workloads.}
\label{tab:single-request}
\centering\small\setlength{\tabcolsep}{5pt}
\begin{tabular}{@{}lclcccccc@{}}
\toprule
 &  &  & \textbf{LongBench v2} & \textbf{RULER} & \textbf{MemAgent} & \textbf{ALB} & \textbf{BFCL-v3} & \textbf{SWE-bench} \\
\cmidrule(lr){4-4}\cmidrule(lr){5-5}\cmidrule(lr){6-6}\cmidrule(lr){7-7}\cmidrule(lr){8-8}\cmidrule(lr){9-9}
Model & $T$ & Method & \resultpair{Speedup}{$\tau$} & \resultpair{Speedup}{$\tau$} & \resultpair{Speedup}{$\tau$} & \resultpair{Speedup}{$\tau$} & \resultpair{Speedup}{$\tau$} & \resultpair{Speedup}{$\tau$} \\
\midrule
\multirow{6}{*}{Qwen3.5-4B} & \multirow{3}{*}{0} & DFlash & \resultpair{2.10$\times$}{3.15} & \resultpair{2.85$\times$}{4.27} & \resultpair{2.18$\times$}{3.26} & \resultpair{3.34$\times$}{5.00} & \resultpair{2.74$\times$}{4.07} & \resultpair{3.05$\times$}{4.52} \\
 &  & DFlash2 & \resultpair{2.23$\times$}{3.45} & \resultpair{3.11$\times$}{4.83} & \resultpair{2.29$\times$}{3.53} & \resultpair{3.45$\times$}{5.34} & \resultpair{2.90$\times$}{4.47} & \resultpair{3.19$\times$}{4.91} \\
 &  & \method{} & \resultpair{{\bfseries\boldmath 2.46$\times$}}{3.60} & \resultpair{{\bfseries\boldmath 3.54$\times$}}{5.34} & \resultpair{{\bfseries\boldmath 2.53$\times$}}{3.69} & \resultpair{{\bfseries\boldmath 3.76$\times$}}{5.62} & \resultpair{{\bfseries\boldmath 2.93$\times$}}{4.48} & \resultpair{{\bfseries\boldmath 3.28$\times$}}{4.98} \\
\addlinespace[2pt]
 & \multirow{3}{*}{1} & DFlash & \resultpair{1.75$\times$}{2.57} & \resultpair{2.48$\times$}{3.61} & \resultpair{1.76$\times$}{2.59} & \resultpair{2.68$\times$}{3.91} & \resultpair{2.45$\times$}{3.56} & \resultpair{2.74$\times$}{3.99} \\
 &  & DFlash2 & \resultpair{1.84$\times$}{2.78} & \resultpair{2.59$\times$}{3.88} & \resultpair{1.82$\times$}{2.76} & \resultpair{2.81$\times$}{4.24} & \resultpair{2.58$\times$}{3.86} & \resultpair{2.87$\times$}{4.31} \\
 &  & \method{} & \resultpair{{\bfseries\boldmath 2.01$\times$}}{2.88} & \resultpair{{\bfseries\boldmath 2.91$\times$}}{4.25} & \resultpair{{\bfseries\boldmath 1.99$\times$}}{2.85} & \resultpair{{\bfseries\boldmath 3.03$\times$}}{4.43} & \resultpair{{\bfseries\boldmath 2.62$\times$}}{3.90} & \resultpair{{\bfseries\boldmath 2.91$\times$}}{4.33} \\
\midrule
\multirow{4}{*}{Qwen3.5-9B} & \multirow{2}{*}{0} & DFlash2 & \resultpair{2.29$\times$}{3.44} & \resultpair{3.22$\times$}{4.88} & \resultpair{2.35$\times$}{3.55} & \resultpair{3.41$\times$}{5.09} & \resultpair{2.94$\times$}{4.39} & \resultpair{{\bfseries\boldmath 3.43$\times$}}{5.13} \\
 &  & \method{} & \resultpair{{\bfseries\boldmath 2.44$\times$}}{3.59} & \resultpair{{\bfseries\boldmath 3.72$\times$}}{5.60} & \resultpair{{\bfseries\boldmath 2.51$\times$}}{3.70} & \resultpair{{\bfseries\boldmath 3.64$\times$}}{5.40} & \resultpair{{\bfseries\boldmath 2.94$\times$}}{4.41} & \resultpair{3.42$\times$}{5.13} \\
\addlinespace[2pt]
 & \multirow{2}{*}{1} & DFlash2 & \resultpair{2.00$\times$}{2.94} & \resultpair{2.89$\times$}{4.21} & \resultpair{1.96$\times$}{2.88} & \resultpair{2.73$\times$}{3.97} & \resultpair{{\bfseries\boldmath 2.77$\times$}}{4.02} & \resultpair{3.01$\times$}{4.36} \\
 &  & \method{} & \resultpair{{\bfseries\boldmath 2.11$\times$}}{3.04} & \resultpair{{\bfseries\boldmath 3.24$\times$}}{4.68} & \resultpair{{\bfseries\boldmath 2.07$\times$}}{2.98} & \resultpair{{\bfseries\boldmath 2.91$\times$}}{4.20} & \resultpair{2.76$\times$}{4.03} & \resultpair{{\bfseries\boldmath 3.05$\times$}}{4.43} \\
\midrule
\multirow{4}{*}{Qwen3.8-27B} & \multirow{2}{*}{0} & DFlash2 & \resultpair{2.98$\times$}{3.83} & \resultpair{3.78$\times$}{4.91} & \resultpair{2.86$\times$}{3.68} & \resultpair{4.40$\times$}{5.62} & \resultpair{{\bfseries\boldmath 3.66$\times$}}{4.69} & \resultpair{4.13$\times$}{5.28} \\
 &  & \method{} & \resultpair{{\bfseries\boldmath 3.14$\times$}}{3.99} & \resultpair{{\bfseries\boldmath 4.33$\times$}}{5.61} & \resultpair{{\bfseries\boldmath 2.99$\times$}}{3.80} & \resultpair{{\bfseries\boldmath 4.56$\times$}}{5.80} & \resultpair{3.64$\times$}{4.67} & \resultpair{{\bfseries\boldmath 4.18$\times$}}{5.35} \\
\addlinespace[2pt]
 & \multirow{2}{*}{1} & DFlash2 & \resultpair{2.60$\times$}{3.32} & \resultpair{3.72$\times$}{4.77} & \resultpair{2.46$\times$}{3.14} & \resultpair{4.00$\times$}{5.08} & \resultpair{2.96$\times$}{3.77} & \resultpair{3.18$\times$}{4.04} \\
 &  & \method{} & \resultpair{{\bfseries\boldmath 2.73$\times$}}{3.44} & \resultpair{{\bfseries\boldmath 3.99$\times$}}{5.11} & \resultpair{{\bfseries\boldmath 2.54$\times$}}{3.21} & \resultpair{{\bfseries\boldmath 4.18$\times$}}{5.28} & \resultpair{{\bfseries\boldmath 2.97$\times$}}{3.78} & \resultpair{{\bfseries\boldmath 3.20$\times$}}{4.07} \\
\bottomrule
\end{tabular}
\end{table*}

%% file: sections/intra-block-modeling.tex
\section{Intra-Block Modeling}
\label{sec:intra-block}
\method{} adopts both block-local components of DFlash2~\citep{dflash2}.
A dynamic two-tap convolution mixes each position with its immediate predecessor using coefficients conditioned on the local hidden state.
After the vocabulary projection, a bilinear path selector scores each position's shortlisted tokens using the preceding token and the current hidden state.
Starting from the known anchor, it greedily chooses a path through the lists for verification.
Training adds candidate cross-entropy under the true predecessor whenever the correct token is on the list.
The path selector chooses proposed tokens.
The history indexer chooses the addresses used to form their representations.

%% file: sections/implementation.tex
\section{Implementation}
We integrate \method{} into SGLang v0.5.23~\citep{sglang} and implement block scoring and paged sparse attention in Triton~\citep{triton}.
The runtime replays separate CUDA graphs for the draft and target verification passes.
After verification, it appends draft KV entries derived from the target features of newly committed tokens and updates the index representatives for the affected blocks.

%% file: sections/evaluation.tex
\section{Evaluation}
\subsection{Experimental Setup}
\paragraph{Models and training.}
Our targets are Qwen3.5-4B, Qwen3.5-9B, and Qwen3.8-27B~\citep{qwen35,qwen35-9b,qwen38-27b}.
We compare \method{} with full-attention DFlash2 on all three targets and with DFlash on 4B.
All drafters have five layers and propose seven tokens per round.
For each target, we train them from scratch for three epochs with the same features and greedy trajectories.
\method{} selects up to 128 history blocks per KV head (Appendix~\ref{app:training}).

\begin{figure*}[t]
\centering
\includegraphics[width=\textwidth]{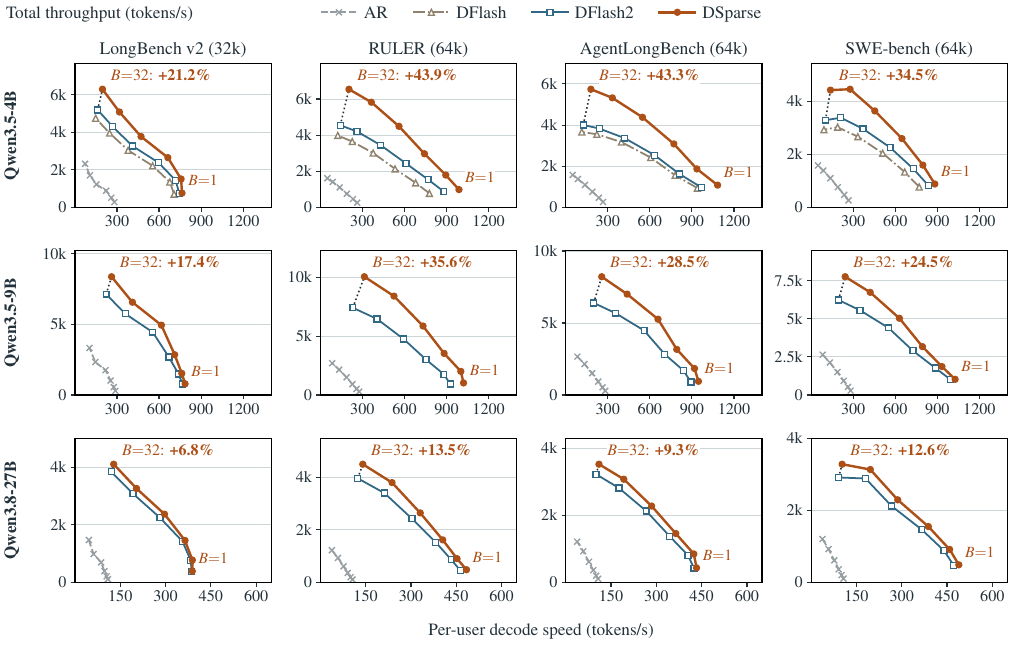}
\caption{Decode throughput versus per-user speed. Percentages give the throughput gain over DFlash2 at 32 concurrent requests.}
\label{fig:throughput}
\end{figure*}

\paragraph{Serving and metrics.}
We use one H200 for 4B (TP=1) and two H200s with tensor parallelism (TP=2) for 9B and 27B.
For Table~\ref{tab:single-request}, we use the same prompts at $T=0$ and $T=1$ and stop at EOS or 768 new tokens.
We draft greedily and accept consecutive matches against target argmax tokens at $T=0$ and full-vocabulary samples at $T=1$.
Acceptance length $\tau$ counts tokens committed per verification round, including the target's correction or bonus token.
We compute decode throughput as total committed tokens divided by total decode time, excluding prefill and its first output token.
We measure speedup over autoregressive (AR) decoding on the same target, hardware, temperature and requests.

\subsection{Single-Request Decoding}
Pooling the six workloads in Table~\ref{tab:single-request}, \method{} improves throughput over DFlash2 by 8.2--9.1\% on 4B, 5.0--5.7\% on 9B, and 3.8--4.3\% on 27B across the two temperatures.
Across targets, $\tau$ increases by 0.14--0.15 tokens at $T=0$ and 0.10--0.11 at $T=1$.

\paragraph{Long-context workloads.}
Following DLite~\citep{dlite}, we provide the context and question without the answer choices on four LongBench~v2 tasks~\citep{longbench2}.
Table~\ref{tab:single-request} pools requests across these tasks.
\method{} improves both throughput and $\tau$ over DFlash2 on all four tasks at both temperatures for every target (Appendix~\ref{app:longbench}).
For each of the 13 RULER tasks~\citep{ruler}, we generate eight prompts with roughly 64k tokens each.
At $T=0$, \method{} commits 0.51--0.72 more tokens per round than DFlash2 on RULER, improving decode throughput by 13.9--15.3\%.

\paragraph{Agentic workloads.}
We time model calls with prior interactions on MemoryAgentBench (\mbox{MemAgent})~\citep{memoryagentbench}, AgentLongBench (ALB)~\citep{agentlongbench}, BFCL-v3~\citep{bfcl} and SWE-bench~\citep{swebench}.
\method{} consistently outperforms DFlash2 on MemAgent and ALB.
On BFCL-v3 and SWE-bench, the two methods differ by less than 3\% in throughput.

On an RTX 5090, \method{} outperforms DFlash2 on all six workloads at both temperatures, with up to 17.6\% higher throughput on Qwen3.5-4B (Appendix~\ref{app:rtx5090}).

\paragraph{Short contexts.}
On Qwen3.5-4B, \method{} and DFlash2 differ by at most 0.4\% in throughput and 0.02 tokens in $\tau$ across all eight general-purpose benchmarks at both temperatures (Appendix~\ref{app:general}).

\subsection{Throughput at Fixed Concurrency}
\label{sec:concurrency}
We evaluate greedy decoding on all three Qwen models at 1, 2, 4, 8, 16, and 32 concurrent requests.
Prompts contain roughly 32k tokens on LongBench~v2 and 64k on RULER, AgentLongBench, and SWE-bench.
We sample requests separately from the single-request evaluation.
For each target, we pre-screen prompts with greedy AR decoding, retaining those that yield at least 40 output tokens on RULER and 256 on the other three workloads.
For each target and concurrency level, all methods use identical batches.
Timing starts after prefill produces every request's first token and ends with the first decoding round in which any request emits EOS or reaches 768 output tokens.

The throughput gain over DFlash2 grows monotonically with concurrency on all four workloads for every target (\figref{fig:throughput}).
Pooling the four workloads, the gain rises from 6.2\% to 29.4\% on 4B, from 4.1\% to 22.5\% on 9B, and from 1.9\% to 9.1\% on 27B.

\subsection{Acceptance Length under Context Extrapolation}
On both Qwen3.5 targets, block-shared sparse attention alone matches DFlash2's pooled $\tau$ to within 0.02 tokens on LongBench~v2 and the agentic workloads.
At 32 concurrent requests, \method{} w/o RiRoPE improves throughput over DFlash2 by 24.2\% on 4B and 18.9\% on 9B, pooled across the four workloads in Section~\ref{sec:concurrency}.
Adding RiRoPE raises these gains to 29.4\% and 22.5\%, respectively (Table~\ref{tab:rirope-concurrency}).

We test RiRoPE on RULER at six lengths from 8K to 256K with eight prompts per task at each length.
We decode one request at a time at $T=0$ until EOS or 248 new tokens.
All three methods produce identical outputs for each prompt and target.

\begin{figure}[!ht]
\centering
\includegraphics[width=\columnwidth]{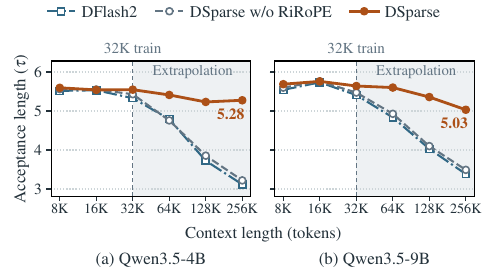}
\caption{Acceptance length on RULER. Shading marks contexts beyond the 32K training prompt limit.}
\label{fig:ruler}
\end{figure}

Without RiRoPE, \method{} tracks DFlash2 as $\tau$ falls sharply beyond the 32K training prompt limit (\figref{fig:ruler}).
Reindexing keeps $\tau$ above five tokens even at 256K, raising it from 3.22 to 5.28 on 4B and from 3.49 to 5.03 on 9B.
The gain holds across all 13 tasks on both targets at 128K and 256K.

\subsection{Drafting Latency}
\begin{figure}[!ht]
\centering
\includegraphics[width=\columnwidth]{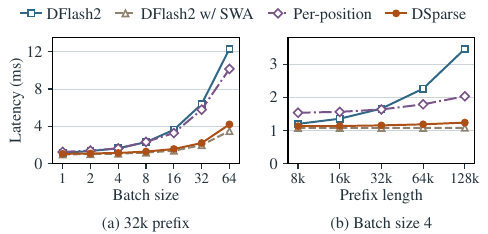}
\caption{Drafting latency on Qwen3.5-4B.}
\label{fig:draft-latency-sweeps}
\end{figure}

We time seven-token proposals on one H200 with a fixed synthetic prefix cache (\figref{fig:draft-latency-sweeps}).
At each layer, the per-position variant projects each draft position's hidden state into one retrieval query per KV head.
All positions select their own history blocks in parallel.
Both variants use the same block budget and RiRoPE.

Across both sweeps, \method{} speeds up drafting by $1.20$--$2.61\times$ over the per-position variant.
At batch size 32 with a 32K prefix, per-position retrieval yields a $1.10\times$ speedup over DFlash2, compared with $2.88\times$ for \method{}.

Sliding-window DFlash2 drafts faster, but \method{} commits more tokens per round and delivers 9.7--57.0\% higher decode throughput at 32 concurrent requests (Appendix~\ref{app:swa}).

%% file: sections/related-work.tex
\section{Related Work}
\paragraph{Parallel drafting.}
DFlash~\citep{dflash} conditions a masked draft block on intermediate target features.
Several parallel drafters model dependencies between nearby output tokens, including DSpark~\citep{dspark}, DFlash2~\citep{dflash2} and DLite~\citep{dlite}.
\method{} adopts DFlash2's intra-block convolution and path selector.

\paragraph{Sparse attention.}
DeepSeek Sparse Attention~\citep{deepseek32} and MiniMax Sparse Attention~\citep{msa} learn retrieval from the attention computed by the model.
We adopt multi-representative block scoring from MSA2~\citep{minimaxm4}.
IndexCache~\citep{indexcache} reduces indexing cost by reusing selected indices across layers.
\method{} batches the search across draft layers while preserving each layer's selection.
SSV~\citep{ssv} optimizes sparse attention during target verification.

\paragraph{Sparse draft attention and KV cache management.}
DLite~\citep{dlite} uses target features to condition draft predictions and can dispense with a drafter-side history KV cache.
Two concurrent works use the target model to guide history selection.
DFly2~\citep{dfly2} pairs each draft layer with a sparse target layer, reuses its indexer-selected KV, and initializes draft attention and feed-forward weights from that layer.
HiDraft~\citep{chen2026hidraftlongcontextspeculative} uses target attention during verification to select distant pages for the next draft.
Its training-free scheme fetches the selected pages of the drafter's own KV cache from host memory as verification proceeds.
\method{} learns which blocks of its own draft KV cache to read, choosing one set per layer and KV head for all positions in a draft block.

%% file: sections/conclusion.tex
\section{Conclusion}
Draft positions can share the history they retrieve while assigning their own attention weights to it.
\method{} uses this property to select one set of history blocks per draft layer and KV head for the entire draft block.
This lets the drafter batch its index queries across layers and reuse loaded keys and values across positions.
On both Qwen3.5 targets, block-shared selection alone preserves the average acceptance length of full-attention DFlash2 on long-context and agentic workloads.
Reindexing the selected history further improves acceptance length, especially beyond the training prompt length.
Across all three targets (4B--27B), the throughput advantage over DFlash2 grows with concurrency on all four long-context workloads.

%% file: sections/impact-statement.tex
\section*{Impact Statement}
Faster long-context decoding can reduce waiting times and the compute required to serve a given workload.
The target retains control over the generated text, so applications inherit its capabilities and risks, including those associated with making large-scale generation cheaper.

%% file: sections/ai-disclosure.tex
\section*{AI Disclosure Statement}
The authors formulated the research questions and designed the methods and experiments.

Under the authors' direction, OpenAI Codex was used to assist with technical discussions, implementing training and inference code, developing benchmarking and plotting scripts, and preparing figures and tables. Generative AI tools also assisted with manuscript drafting, language editing, and reference checks. 
 
All reported performance results were obtained from GPU experiments. The authors reviewed and tested the implementation, verified the reported results against archived measurements, and checked the technical claims and references. The authors finalized the manuscript and take full responsibility for its content.

%% file: sections/training-settings.tex
\section{Training Settings}
\label{app:training}
\subsection{Training Data}
We sampled 247,652 conversation prefixes by source and length (Table~\ref{tab:training-mixture}), deduplicating by token sequence and normalized text and screening for lexical overlap with 12 evaluation datasets.
Both Qwen3.5 targets used the 4B model's input IDs.
Re-encoding the same prefixes with the Qwen3.8-27B chat template and tokenizer preserved all length bins.

Each target greedily regenerated the final response with thinking disabled and a limit of 3,072 new tokens.
We discarded responses shorter than eight tokens without replacement, counting any emitted stop token.
All drafters for a given target trained on the same retained responses.

\begin{table}[!ht]
\centering
\caption{Training prefixes by source and length, and trajectories retained after response filtering.}
\label{tab:training-mixture}
\small\setlength{\tabcolsep}{2pt}
\begin{tabular*}{\linewidth}{@{\extracolsep{\fill}}lrrrrrrrrrrr@{}}
\toprule
 & \multicolumn{5}{c}{Shared prefixes ($\times$1,024 tokens)}
 & \multicolumn{2}{c}{Retained, 4B} & \multicolumn{2}{c}{Retained, 9B} & \multicolumn{2}{c}{Retained, 27B} \\
\cmidrule(lr){2-6}\cmidrule(lr){7-8}\cmidrule(lr){9-10}\cmidrule(l){11-12}
Source & $<2$ & $[2,4)$ & $[4,8)$ & $[8,16)$ & $[16,32]$ & Count & \% & Count & \% & Count & \% \\
\midrule
Open-PerfectBlend & 47,360 & 3,840 & 0 & 0 & 0 & 50,929 & 20.97 & 50,937 & 20.83 & 50,921 & 20.87 \\
WildChat & 0 & 8,960 & 6,400 & 2,304 & 256 & 17,883 & 7.36 & 17,885 & 7.32 & 17,876 & 7.33 \\
Super-NaturalInstructions & 0 & 0 & 2,560 & 3,072 & 2,048 & 5,415 & 2.23 & 5,382 & 2.20 & 5,344 & 2.19 \\
Nemotron Post-Training v2 (math) & 30,720 & 0 & 0 & 0 & 0 & 28,991 & 11.94 & 30,720 & 12.57 & 30,720 & 12.59 \\
Nemotron Post-Training v2 (STEM) & 20,480 & 0 & 0 & 0 & 0 & 20,477 & 8.43 & 20,477 & 8.38 & 20,480 & 8.39 \\
Nemotron Post-Training v2 (code) & 25,600 & 0 & 0 & 0 & 0 & 25,596 & 10.54 & 25,597 & 10.47 & 25,594 & 10.49 \\
Nemotron SFT SWE v2 & 640 & 640 & 9,600 & 8,960 & 4,654 & 24,494 & 10.09 & 24,494 & 10.02 & 24,494 & 10.04 \\
MDCure & 640 & 5,120 & 4,480 & 0 & 0 & 9,769 & 4.02 & 9,672 & 3.96 & 9,325 & 3.82 \\
HotpotQA & 0 & 640 & 9,600 & 2,560 & 0 & 12,799 & 5.27 & 12,799 & 5.24 & 12,719 & 5.21 \\
LongCite & 0 & 0 & 0 & 4,268 & 3,423 & 7,691 & 3.17 & 7,691 & 3.15 & 7,691 & 3.15 \\
arXiv summarization & 0 & 320 & 2,240 & 3,072 & 768 & 6,400 & 2.64 & 6,400 & 2.62 & 6,400 & 2.62 \\
GovReport & 0 & 320 & 2,240 & 3,072 & 768 & 6,400 & 2.64 & 6,400 & 2.62 & 6,400 & 2.62 \\
Nemotron Agentic v1 (tool calling) & 2,304 & 14,336 & 1,280 & 0 & 0 & 17,920 & 7.38 & 17,920 & 7.33 & 17,920 & 7.34 \\
Nemotron Agentic v1 (interactive agent) & 0 & 4,224 & 3,810 & 73 & 0 & 8,107 & 3.34 & 8,107 & 3.32 & 8,107 & 3.32 \\
\midrule
Total & 127,744 & 38,400 & 42,210 & 27,381 & 11,917 & 242,871 & 100.00 & 244,481 & 100.00 & 243,991 & 100.00 \\
\midrule
 & \multicolumn{5}{c}{Share in each length bin after filtering (\%)}
 & \multicolumn{6}{c}{Prefixes with $\geq$8,192 tokens} \\
\cmidrule(lr){2-6}\cmidrule(l){7-12}
Qwen3.5-4B & 51.77 & 15.73 & 16.86 & 10.90 & 4.74 & \multicolumn{6}{c}{37,986 (15.64\%)} \\
Qwen3.5-9B & 52.13 & 15.61 & 16.73 & 10.81 & 4.71 & \multicolumn{6}{c}{37,962 (15.53\%)} \\
Qwen3.8-27B & 52.22 & 15.57 & 16.66 & 10.82 & 4.72 & \multicolumn{6}{c}{37,922 (15.54\%)} \\
\bottomrule
\end{tabular*}
\end{table}

\subsection{Model and Optimization}
\begin{center}
\small
\begin{tabular}{@{}lccc@{}}
\toprule
Setting & Qwen3.5-4B & Qwen3.5-9B & Qwen3.8-27B \\
\midrule
Draft hidden width / FFN width & 2,560 / 9,728 & 4,096 / 12,288 & 5,120 / 17,408 \\
Target layers (zero-indexed) & \multicolumn{2}{c}{1, 8, 15, 22, 29} & 5, 19, 33, 47, 61 \\
Training GPUs & \multicolumn{2}{c}{4 H200s per run} & 8 H200s per run \\
\midrule
Draft layers & \multicolumn{3}{c}{5} \\
Query heads / KV heads / head dimension & \multicolumn{3}{c}{32 / 8 / 128} \\
Frozen shared weights & \multicolumn{3}{c}{Embedding, LM head} \\
Draft block & \multicolumn{3}{c}{1 anchor + 7 masks} \\
Selector candidates per position (DFlash2, \method{}) & \multicolumn{3}{c}{16} \\
\midrule
Global batch / epochs / anchors per trajectory per epoch & \multicolumn{3}{c}{64 conversations / 3 / up to 512} \\
Optimizer / peak learning rate & \multicolumn{3}{c}{AdamW / $6\times 10^{-4}$} \\
Schedule & \multicolumn{3}{c}{4\% warmup, cosine to zero} \\
Position-weight decay $\gamma$ & \multicolumn{3}{c}{4} \\
\bottomrule
\end{tabular}
\end{center}

For 27B, six GPUs extract frozen target features online and two train the drafter.
DFlash2 and \method{} use the same position weights for the backbone and selector losses.
Each 32-dimensional \method{} indexer selects up to 128 blocks of 16 tokens per KV head.
After one dense epoch, the indexer warms up at $10^{-3}$ for half an epoch alongside the dense backbone.
Both follow the backbone schedule for the final 1.5 epochs of sparse training.

%% file: sections/kernel-measurements.tex
\section{System-Level Ablations}
\label{app:system}
We evaluate both optimizations in \method{} for Qwen3.5-4B on one H200.
We time each operation separately and also measure the complete proposal, from the anchor embedding lookup through history indexing, the five draft layers, the vocabulary projection and the selector.
Timing ends when the seven proposed token IDs are ready, before target verification.

\subsection{Batched History Indexing}
\label{app:index-batching}
Layer-wise indexing projects queries, scores history blocks and selects the top-$k$ blocks at the start of each layer.
Batched indexing performs these operations across all five layers before the backbone runs.
Both schedules use the same weights, synthetic prefix cache and attention kernel, with CUDA Graphs on a single stream.
They produce identical queries, selected blocks and proposed token IDs in every configuration.

Table~\ref{tab:index-batching} reports median latency over 30 paired trials with randomized execution order.
After warmup, each trial averages 100 graph replays for indexing alone and 10 for the complete proposal.
For indexing alone, the layer-wise schedule runs the five retrievals consecutively.
For the complete proposal, it interleaves them with the draft layers.

\begin{table}[!ht]
\centering
\caption{Layer-wise and batched history indexing across five draft layers.}
\label{tab:index-batching}
\small
\begin{tabular}{@{}lrrrr@{\hspace{1.5em}}rrr@{}}
\toprule
 & & \multicolumn{3}{c}{History indexing ($\mu$s)} & \multicolumn{3}{c}{Complete proposal (ms)} \\
\cmidrule(lr){3-5}\cmidrule(l){6-8}
Prefix & Batch & Layer-wise & Batched & Speedup & Layer-wise & Batched & Speedup \\
\midrule
\multirow{4}{*}{32K} & 1 & 118.77 & 27.83 & $4.27\times$ & 1.166 & 1.056 & $1.10\times$ \\
 & 4 & 125.26 & 38.12 & $3.29\times$ & 1.263 & 1.157 & $1.09\times$ \\
 & 16 & 159.66 & 83.23 & $1.92\times$ & 1.649 & 1.553 & $1.06\times$ \\
 & 32 & 207.49 & 141.60 & $1.47\times$ & 2.257 & 2.181 & $1.03\times$ \\
\midrule
\multirow{4}{*}{64K} & 1 & 197.09 & 45.19 & $4.36\times$ & 1.337 & 1.091 & $1.23\times$ \\
 & 4 & 218.04 & 76.96 & $2.83\times$ & 1.419 & 1.192 & $1.19\times$ \\
 & 16 & 331.03 & 172.37 & $1.92\times$ & 1.825 & 1.647 & $1.11\times$ \\
 & 32 & 403.75 & 273.03 & $1.48\times$ & 2.458 & 2.317 & $1.06\times$ \\
\bottomrule
\end{tabular}
\end{table}

\subsection{Block-Shared Attention Kernel}
\label{app:kernel}
For each KV head, the shared selection lets a GPU thread block (CTA) process $C$ draft positions together.
We analyze how $C$ affects padding and KV reuse.

\paragraph{Tensor Core efficiency.}
Let $G$ be the number of query heads per KV head and $d$ the head dimension.
With per-position selection, a straightforward kernel processes each position independently, giving the query matrix $Q$ only $G$ rows per KV head.
With a shared selection, we pack $CG$ rows into $Q$.
For a tile of $N$ history tokens with keys $K$ and values $V$, the score and value products are
\[
  \underbrace{Q}_{CG\times d}\,
  \underbrace{K^\top}_{d\times N}
  \qquad\text{and}\qquad
  \underbrace{A}_{CG\times N}\,
  \underbrace{V}_{N\times d},
\]
where $A$ contains the attention weights for this tile.
Both products map queries to the row dimension of a matrix multiply-accumulate instruction.
For example, the BF16 warp-level \texttt{mma.sync} instruction with shape \texttt{m16n8k16} computes 16 output rows at a time~\citep{nvidia-ptx}.
When $G<16$, one position fills only $G$ of these rows, leaving room for queries from other positions.
Our Triton kernel pads $CG$ to the smallest power of two $R$ satisfying $R\geq CG$ and $R\geq16$.
The fraction of useful rows is therefore $CG/R$.

\paragraph{KV reuse.}
We define useful arithmetic intensity as the FLOPs in $QK^\top$ and $AV$ per byte of history KV loaded, excluding operations on padded rows.
Counting a multiply-add as two FLOPs, the $C$ positions require $4CGNd$ useful FLOPs.
With $b$ bytes per element, processing the positions independently reads $2CNdb$ bytes for an intensity of $2G/b$ FLOPs per byte.
With a shared selection, the CTA loads $K$ and $V$ once for all $C$ positions, yielding
\[
  \mathcal{I}_{\mathrm{KV}} = \frac{4CGNd}{2Ndb} = \frac{2CG}{b}
  \quad\text{FLOPs/byte}.
\]
This $C$-fold increase holds even when a single position already fills the tile.
Under RiRoPE, the shared ordering also gives each history key the same rank across all $CG$ rows, so the CTA rotates each key just once.

\paragraph{Hardware measurements.}
We use target prefill activations from 64 held-out prompts, each truncated to 8,192 history tokens, and distribute their KV blocks across randomly assigned physical pages.
We vary $C$ while holding weights, inputs and history partitioning fixed.
All positions share the same selection even when executed separately ($C=1$).
All variants produce identical first-layer attention outputs and proposed token IDs.

Our Qwen3.5-4B drafter has $G=32/8=4$ and uses BF16 ($b=2$).
For $C=1,4,8$, the useful arithmetic intensities are 4, 16 and 32 FLOPs/byte, respectively.
At batch size 16, we use Nsight Compute to count Tensor pipeline instructions and HBM reads in the first layer's history partition kernel (Table~\ref{tab:kernel-counters}).
To estimate KV traffic for the batch, we count 2,048 selected tokens per KV head, eight KV heads per request and $8/C$ loads of each tile.
Each token contributes a 128-dimensional BF16 key and value per head.
The measured HBM traffic also includes reads from the RiRoPE rotation tables.

\begin{table}[!ht]
\centering
\caption{Query packing and first-layer attention at batch size 16.}
\label{tab:kernel-counters}
\small
\begin{tabular}{@{}rrrrrr@{}}
\toprule
 & \multicolumn{2}{c}{Analytical model} & \multicolumn{2}{c}{Partition kernel} & First-layer attention \\
\cmidrule(lr){2-3}\cmidrule(lr){4-5}\cmidrule(l){6-6}
$C$ & Active / total rows & KV reads (GB) & Tensor pipe instructions & HBM reads (GB) & Latency (ms) \\
\midrule
1 & 4 / 16  & 1.074 & 4,243,456 & 1.069 & 0.4698 \\
4 & 16 / 16 & 0.268 & 1,060,864 & 0.269 & 0.1308 \\
8 & 32 / 32 & 0.134 & 1,060,864 & 0.137 & 0.0854 \\
\bottomrule
\end{tabular}
\end{table}

Packing four positions instead of one reduces the total rows processed per history tile across the draft block from $8\times16=128$ to $2\times16=32$.
The Tensor pipeline instruction count falls by the same factor of four.
Going from four to eight positions leaves the instruction count unchanged, yet HBM reads fall from 0.269 to 0.137\,GB and first-layer attention speeds up by $1.53\times$.
Across the full sweep, HBM reads fall by a factor of $7.80$, close to the eightfold reduction in modeled KV traffic.

\paragraph{Impact on drafting latency.}
We measure latency separately from profiling.
Table~\ref{tab:kernel-packing} reports the median over 11 interleaved timing repetitions in randomized order, each averaging five CUDA Graph replays after warmup.
In both tables, first-layer attention latency includes key rotation and any merge of partial outputs.

\begin{table}[!ht]
\centering
\caption{Draft latency by number of draft positions per CTA.}
\label{tab:kernel-packing}
\small
\begin{tabular}{@{}rrrr@{\hspace{1.5em}}rrr@{}}
\toprule
 & \multicolumn{3}{c}{Single-layer attention (ms)} & \multicolumn{3}{c}{Complete proposal (ms)} \\
\cmidrule(lr){2-4}\cmidrule(l){5-7}
Batch & 1 position & 4 positions & 8 positions & 1 position & 4 positions & 8 positions \\
\midrule
1  & 0.0347 & 0.0136 & 0.0117 & 1.4053 & 1.2929 & 1.2888 \\
4  & 0.1288 & 0.0407 & 0.0271 & 1.9854 & 1.5428 & 1.4790 \\
16 & 0.4698 & 0.1308 & 0.0854 & 4.1359 & 2.4463 & 2.2052 \\
64 & 1.7889 & 0.4524 & 0.2524 & 13.0020 & 6.3636 & 5.3644 \\
\bottomrule
\end{tabular}
\end{table}

The two optimizations show complementary trends with batch size.
Batching retrieval helps most at batch size 1 for both prefix lengths.
At 64K, its proposal speedup falls from $1.23\times$ at batch size 1 to $1.06\times$ at batch size 32.
In the 8K attention experiment, the proposal speedup from packing eight positions per CTA instead of one grows from $1.09\times$ at batch size 1 to $2.42\times$ at batch size 64.

%% file: sections/position-reindexing.tex
\section{Effect of Position Reindexing}
\label{app:rirope}

\begingroup
\setlength{\intextsep}{6pt}
\renewcommand{\arraystretch}{0.94}
For both Qwen3.5 targets, \method{} w/o RiRoPE retains the original positions during training and inference.
We keep the training trajectories, optimization schedule, indexer architecture and retrieval budget fixed.

\subsection{Single-Request Decoding}
On the five workloads in Table~\ref{tab:rirope}, \method{} w/o RiRoPE matches DFlash2's pooled $\tau$ to within 0.02 tokens and improves throughput by 2.4--5.6\%.
Reindexing further raises $\tau$ by 0.09--0.13 tokens and throughput by 2.5--3.3\%.

\input{tables/rirope}

\subsection{Throughput at Fixed Concurrency}
On the same batches as in Section~\ref{sec:concurrency}, \method{} w/o RiRoPE improves throughput over DFlash2 in all 48 combinations of target, workload and concurrency.
Reindexing further increases both $\tau$ and throughput in every setting (\figref{fig:rirope-concurrency}).

\begin{figure}[!ht]
\centering
\includegraphics[width=\textwidth]{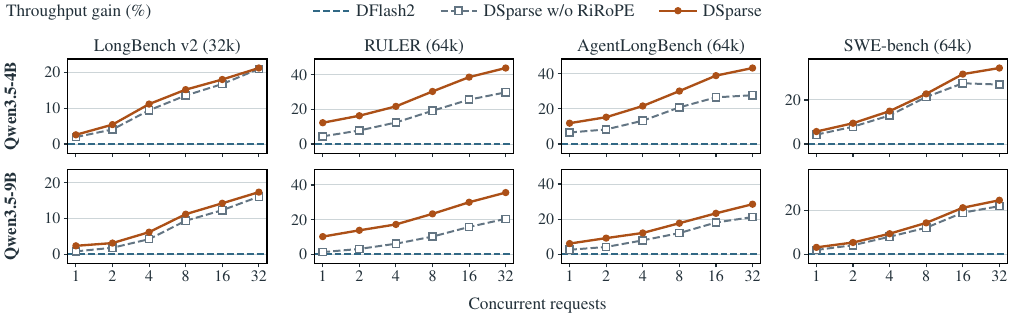}
\caption{Decode throughput gain over DFlash2 with and without position reindexing.}
\label{fig:rirope-concurrency}
\end{figure}

At 32 concurrent requests, \method{} w/o RiRoPE cuts time per decode round by 19.3\% on 4B and 15.8\% on 9B (Table~\ref{tab:rirope-concurrency}).
Reindexing raises $\tau$ by 0.19 and 0.17 tokens, respectively, with less than 1\% change in round time.

\input{tables/rirope_concurrency}
\endgroup

%% file: tables/rirope.tex
\begin{table}[!ht]
\caption{Single-request decode speedup over AR and acceptance length with and without position reindexing.}
\label{tab:rirope}
\centering\small\setlength{\tabcolsep}{5pt}
\begin{tabular}{@{}lclccccc@{}}
\toprule
 &  &  & \textbf{LongBench v2} & \textbf{MemAgent} & \textbf{ALB} & \textbf{BFCL-v3} & \textbf{SWE-bench} \\
\cmidrule(lr){4-4}\cmidrule(lr){5-5}\cmidrule(lr){6-6}\cmidrule(lr){7-7}\cmidrule(lr){8-8}
Model & $T$ & Method & \resultpair{Speedup}{$\tau$} & \resultpair{Speedup}{$\tau$} & \resultpair{Speedup}{$\tau$} & \resultpair{Speedup}{$\tau$} & \resultpair{Speedup}{$\tau$} \\
\midrule
\multirow{6}{*}{Qwen3.5-4B} & \multirow{3}{*}{0} & DFlash2 & \resultpair{2.23$\times$}{3.45} & \resultpair{2.29$\times$}{3.53} & \resultpair{3.45$\times$}{5.34} & \resultpair{2.90$\times$}{4.47} & \resultpair{3.19$\times$}{4.91} \\
 &  & \method{} w/o RiRoPE & \resultpair{2.37$\times$}{3.47} & \resultpair{2.46$\times$}{3.57} & \resultpair{3.63$\times$}{5.41} & \resultpair{2.91$\times$}{4.44} & \resultpair{3.23$\times$}{4.89} \\
 &  & \method{} & \resultpair{{\bfseries\boldmath 2.46$\times$}}{3.60} & \resultpair{{\bfseries\boldmath 2.53$\times$}}{3.69} & \resultpair{{\bfseries\boldmath 3.76$\times$}}{5.62} & \resultpair{{\bfseries\boldmath 2.93$\times$}}{4.48} & \resultpair{{\bfseries\boldmath 3.28$\times$}}{4.98} \\
\addlinespace[2pt]
 & \multirow{3}{*}{1} & DFlash2 & \resultpair{1.84$\times$}{2.78} & \resultpair{1.82$\times$}{2.76} & \resultpair{2.81$\times$}{4.24} & \resultpair{2.58$\times$}{3.86} & \resultpair{2.87$\times$}{4.31} \\
 &  & \method{} w/o RiRoPE & \resultpair{1.95$\times$}{2.80} & \resultpair{1.94$\times$}{2.78} & \resultpair{2.93$\times$}{4.27} & \resultpair{2.60$\times$}{3.86} & \resultpair{2.90$\times$}{4.30} \\
 &  & \method{} & \resultpair{{\bfseries\boldmath 2.01$\times$}}{2.88} & \resultpair{{\bfseries\boldmath 1.99$\times$}}{2.85} & \resultpair{{\bfseries\boldmath 3.03$\times$}}{4.43} & \resultpair{{\bfseries\boldmath 2.62$\times$}}{3.90} & \resultpair{{\bfseries\boldmath 2.91$\times$}}{4.33} \\
\midrule
\multirow{6}{*}{Qwen3.5-9B} & \multirow{3}{*}{0} & DFlash2 & \resultpair{2.29$\times$}{3.44} & \resultpair{2.35$\times$}{3.55} & \resultpair{3.41$\times$}{5.09} & \resultpair{2.94$\times$}{4.39} & \resultpair{{\bfseries\boldmath 3.43$\times$}}{5.13} \\
 &  & \method{} w/o RiRoPE & \resultpair{2.35$\times$}{3.45} & \resultpair{2.43$\times$}{3.57} & \resultpair{3.48$\times$}{5.14} & \resultpair{{\bfseries\boldmath 2.96$\times$}}{4.41} & \resultpair{3.41$\times$}{5.09} \\
 &  & \method{} & \resultpair{{\bfseries\boldmath 2.44$\times$}}{3.59} & \resultpair{{\bfseries\boldmath 2.51$\times$}}{3.70} & \resultpair{{\bfseries\boldmath 3.64$\times$}}{5.40} & \resultpair{2.94$\times$}{4.41} & \resultpair{3.42$\times$}{5.13} \\
\addlinespace[2pt]
 & \multirow{3}{*}{1} & DFlash2 & \resultpair{2.00$\times$}{2.94} & \resultpair{1.96$\times$}{2.88} & \resultpair{2.73$\times$}{3.97} & \resultpair{{\bfseries\boldmath 2.77$\times$}}{4.02} & \resultpair{3.01$\times$}{4.36} \\
 &  & \method{} w/o RiRoPE & \resultpair{2.06$\times$}{2.94} & \resultpair{2.02$\times$}{2.89} & \resultpair{2.81$\times$}{4.03} & \resultpair{2.76$\times$}{4.01} & \resultpair{3.03$\times$}{4.39} \\
 &  & \method{} & \resultpair{{\bfseries\boldmath 2.11$\times$}}{3.04} & \resultpair{{\bfseries\boldmath 2.07$\times$}}{2.98} & \resultpair{{\bfseries\boldmath 2.91$\times$}}{4.20} & \resultpair{2.76$\times$}{4.03} & \resultpair{{\bfseries\boldmath 3.05$\times$}}{4.43} \\
\bottomrule
\end{tabular}
\end{table}

%% file: tables/rirope_concurrency.tex
\begin{table}[!ht]
\caption{Decode performance pooled across the four workloads at 32 concurrent requests.}
\label{tab:rirope-concurrency}
\centering\small\setlength{\tabcolsep}{8pt}
\begin{tabular}{@{}llrrrr@{}}
\toprule
Model & Method & $\tau$ & ms/round & Tokens/s & Gain over DFlash2 \\
\midrule
\multirow{3}{*}{Qwen3.5-4B} & DFlash2 & 4.546 & 31.34 & 4,641.74 & --- \\
 & \method{} w/o RiRoPE & 4.556 & 25.30 & 5,763.54 & +24.17\% \\
 & \method{} & 4.749 & 25.31 & 6,004.70 & +29.36\% \\
\midrule
\multirow{3}{*}{Qwen3.5-9B} & DFlash2 & 4.531 & 21.37 & 6,783.03 & --- \\
 & \method{} w/o RiRoPE & 4.534 & 17.99 & 8,064.69 & +18.90\% \\
 & \method{} & 4.701 & 18.10 & 8,309.35 & +22.50\% \\
\bottomrule
\end{tabular}
\end{table}

%% file: sections/additional-results.tex
\section{Additional Single-Request Results}
\begingroup
\setlength{\intextsep}{6pt}
\renewcommand{\arraystretch}{0.95}
\subsection{LongBench v2 Breakdown}
\label{app:longbench}
Table~\ref{tab:longbench} breaks down the LongBench~v2 column of Table~\ref{tab:single-request} by task.
At $T=0$, the largest gains in $\tau$ over DFlash2 occur on dialogue history for 4B and 27B and on in-context learning for 9B.

\input{tables/longbench}

\subsection{General-Purpose Workloads}
\label{app:general}
Table~\ref{tab:general} reports single-request decode speedup over AR and acceptance length on Qwen3.5-4B at $T=0$ and $T=1$.
For math, we use GSM8K~\citep{gsm8k}, MATH-500~\citep{math500} and AIME 2025~\citep{aime25}.
For code, we use HumanEval~\citep{humaneval}, MBPP~\citep{mbpp} and LiveCodeBench~\citep{lcb}.
For chat, we use MT-Bench~\citep{mtbench} and Alpaca~\citep{alpaca}.

\input{tables/general}

\subsection{Single-Request Decoding on a Consumer GPU}
\label{app:rtx5090}
We use the same 4B checkpoints and prompts on a single RTX 5090 as on the H200 (Table~\ref{tab:rtx5090}).
Pooling the six workloads, \method{} improves decode throughput over DFlash2 by 12.1\% at $T=0$ and 9.7\% at $T=1$.

\input{tables/rtx5090}
\endgroup

%% file: tables/longbench.tex
\begin{table}[!ht]
\caption{Single-request decode speedup over AR and acceptance length by LongBench v2 task.}
\label{tab:longbench}
\centering\small\setlength{\tabcolsep}{7pt}
\begin{tabular}{@{}lclcccc@{}}
\toprule
 &  &  & \textbf{Multi-doc. QA} & \textbf{In-context learning} & \textbf{Code repository} & \textbf{Dialogue history} \\
\cmidrule(lr){4-4}\cmidrule(lr){5-5}\cmidrule(lr){6-6}\cmidrule(lr){7-7}
Model & $T$ & Method & \resultpair{Speedup}{$\tau$} & \resultpair{Speedup}{$\tau$} & \resultpair{Speedup}{$\tau$} & \resultpair{Speedup}{$\tau$} \\
\midrule
\multirow{6}{*}{Qwen3.5-4B} & \multirow{3}{*}{0} & DFlash & \resultpair{1.99$\times$}{2.98} & \resultpair{2.06$\times$}{3.09} & \resultpair{1.91$\times$}{2.88} & \resultpair{3.07$\times$}{4.61} \\
 &  & DFlash2 & \resultpair{2.12$\times$}{3.27} & \resultpair{2.17$\times$}{3.35} & \resultpair{2.05$\times$}{3.17} & \resultpair{3.19$\times$}{4.95} \\
 &  & \method{} & \resultpair{{\bfseries\boldmath 2.32$\times$}}{3.39} & \resultpair{{\bfseries\boldmath 2.47$\times$}}{3.58} & \resultpair{{\bfseries\boldmath 2.26$\times$}}{3.29} & \resultpair{{\bfseries\boldmath 3.49$\times$}}{5.19} \\
\addlinespace[2pt]
 & \multirow{3}{*}{1} & DFlash & \resultpair{1.68$\times$}{2.45} & \resultpair{1.66$\times$}{2.45} & \resultpair{1.58$\times$}{2.33} & \resultpair{2.39$\times$}{3.56} \\
 &  & DFlash2 & \resultpair{1.77$\times$}{2.66} & \resultpair{1.76$\times$}{2.67} & \resultpair{1.66$\times$}{2.52} & \resultpair{2.51$\times$}{3.86} \\
 &  & \method{} & \resultpair{{\bfseries\boldmath 1.92$\times$}}{2.74} & \resultpair{{\bfseries\boldmath 1.98$\times$}}{2.81} & \resultpair{{\bfseries\boldmath 1.83$\times$}}{2.61} & \resultpair{{\bfseries\boldmath 2.70$\times$}}{3.97} \\
\midrule
\multirow{4}{*}{Qwen3.5-9B} & \multirow{2}{*}{0} & DFlash2 & \resultpair{2.15$\times$}{3.23} & \resultpair{2.31$\times$}{3.48} & \resultpair{2.12$\times$}{3.18} & \resultpair{3.40$\times$}{5.13} \\
 &  & \method{} & \resultpair{{\bfseries\boldmath 2.27$\times$}}{3.34} & \resultpair{{\bfseries\boldmath 2.54$\times$}}{3.72} & \resultpair{{\bfseries\boldmath 2.26$\times$}}{3.31} & \resultpair{{\bfseries\boldmath 3.59$\times$}}{5.35} \\
\addlinespace[2pt]
 & \multirow{2}{*}{1} & DFlash2 & \resultpair{1.91$\times$}{2.79} & \resultpair{1.92$\times$}{2.83} & \resultpair{1.79$\times$}{2.62} & \resultpair{2.85$\times$}{4.21} \\
 &  & \method{} & \resultpair{{\bfseries\boldmath 2.00$\times$}}{2.87} & \resultpair{{\bfseries\boldmath 2.10$\times$}}{3.00} & \resultpair{{\bfseries\boldmath 1.88$\times$}}{2.69} & \resultpair{{\bfseries\boldmath 3.02$\times$}}{4.40} \\
\midrule
\multirow{4}{*}{Qwen3.8-27B} & \multirow{2}{*}{0} & DFlash2 & \resultpair{2.81$\times$}{3.61} & \resultpair{2.93$\times$}{3.76} & \resultpair{2.73$\times$}{3.49} & \resultpair{4.16$\times$}{5.38} \\
 &  & \method{} & \resultpair{{\bfseries\boldmath 2.93$\times$}}{3.72} & \resultpair{{\bfseries\boldmath 3.16$\times$}}{3.99} & \resultpair{{\bfseries\boldmath 2.91$\times$}}{3.68} & \resultpair{{\bfseries\boldmath 4.43$\times$}}{5.67} \\
\addlinespace[2pt]
 & \multirow{2}{*}{1} & DFlash2 & \resultpair{2.45$\times$}{3.12} & \resultpair{2.52$\times$}{3.22} & \resultpair{2.35$\times$}{3.00} & \resultpair{3.74$\times$}{4.79} \\
 &  & \method{} & \resultpair{{\bfseries\boldmath 2.54$\times$}}{3.21} & \resultpair{{\bfseries\boldmath 2.71$\times$}}{3.41} & \resultpair{{\bfseries\boldmath 2.45$\times$}}{3.09} & \resultpair{{\bfseries\boldmath 3.99$\times$}}{5.06} \\
\bottomrule
\end{tabular}
\end{table}

%% file: tables/general.tex
\begin{table}[!ht]
\caption{Single-request decode speedup and acceptance length on general-purpose workloads with Qwen3.5-4B.}
\label{tab:general}
\centering\small\setlength{\tabcolsep}{2pt}
\begin{tabular}{@{}clcccccccc@{}}
\toprule
 &  & \textbf{GSM8K} & \textbf{MATH-500} & \textbf{AIME 2025} & \textbf{HumanEval} & \textbf{MBPP} & \textbf{LiveCodeBench} & \textbf{MT-Bench} & \textbf{Alpaca} \\
\cmidrule(lr){3-3}\cmidrule(lr){4-4}\cmidrule(lr){5-5}\cmidrule(lr){6-6}\cmidrule(lr){7-7}\cmidrule(lr){8-8}\cmidrule(lr){9-9}\cmidrule(lr){10-10}
$T$ & Method & \resultpair{Speedup}{$\tau$} & \resultpair{Speedup}{$\tau$} & \resultpair{Speedup}{$\tau$} & \resultpair{Speedup}{$\tau$} & \resultpair{Speedup}{$\tau$} & \resultpair{Speedup}{$\tau$} & \resultpair{Speedup}{$\tau$} & \resultpair{Speedup}{$\tau$} \\
\midrule
 & DFlash & \resultpair{3.35$\times$}{4.88} & \resultpair{3.38$\times$}{4.93} & \resultpair{3.17$\times$}{4.63} & \resultpair{3.22$\times$}{4.71} & \resultpair{2.68$\times$}{3.92} & \resultpair{2.53$\times$}{3.70} & \resultpair{2.10$\times$}{3.07} & \resultpair{1.84$\times$}{2.68} \\
0 & DFlash2 & \resultpair{3.51$\times$}{5.30} & \resultpair{3.55$\times$}{5.36} & \resultpair{3.32$\times$}{5.02} & \resultpair{3.36$\times$}{5.10} & \resultpair{2.85$\times$}{4.32} & \resultpair{2.68$\times$}{4.06} & \resultpair{2.21$\times$}{3.35} & \resultpair{1.94$\times$}{2.94} \\
 & \textbf{\method{}} & \resultpair{3.51$\times$}{5.30} & \resultpair{3.55$\times$}{5.36} & \resultpair{3.31$\times$}{5.02} & \resultpair{3.35$\times$}{5.10} & \resultpair{2.85$\times$}{4.32} & \resultpair{2.67$\times$}{4.05} & \resultpair{2.21$\times$}{3.35} & \resultpair{1.95$\times$}{2.95} \\
\midrule
 & DFlash & \resultpair{3.13$\times$}{4.45} & \resultpair{3.04$\times$}{4.33} & \resultpair{2.74$\times$}{3.91} & \resultpair{2.79$\times$}{3.99} & \resultpair{2.26$\times$}{3.23} & \resultpair{2.14$\times$}{3.06} & \resultpair{1.82$\times$}{2.60} & \resultpair{1.57$\times$}{2.24} \\
1 & DFlash2 & \resultpair{3.26$\times$}{4.79} & \resultpair{3.20$\times$}{4.70} & \resultpair{2.85$\times$}{4.20} & \resultpair{2.90$\times$}{4.29} & \resultpair{2.37$\times$}{3.50} & \resultpair{2.24$\times$}{3.31} & \resultpair{1.87$\times$}{2.77} & \resultpair{1.63$\times$}{2.41} \\
 & \textbf{\method{}} & \resultpair{3.26$\times$}{4.79} & \resultpair{3.19$\times$}{4.69} & \resultpair{2.85$\times$}{4.20} & \resultpair{2.90$\times$}{4.29} & \resultpair{2.37$\times$}{3.51} & \resultpair{2.24$\times$}{3.31} & \resultpair{1.87$\times$}{2.77} & \resultpair{1.63$\times$}{2.41} \\
\bottomrule
\end{tabular}
\end{table}

%% file: tables/rtx5090.tex
\begin{table}[!ht]
\caption{Single-request decode speedup over AR and acceptance length on Qwen3.5-4B with an RTX 5090.}
\label{tab:rtx5090}
\centering\small\setlength{\tabcolsep}{6pt}
\begin{tabular}{@{}clcccccc@{}}
\toprule
 &  & \textbf{LongBench v2} & \textbf{RULER} & \textbf{MemAgent} & \textbf{ALB} & \textbf{BFCL-v3} & \textbf{SWE-bench} \\
\cmidrule(lr){3-3}\cmidrule(lr){4-4}\cmidrule(lr){5-5}\cmidrule(lr){6-6}\cmidrule(lr){7-7}\cmidrule(lr){8-8}
$T$ & Method & \resultpair{Speedup}{$\tau$} & \resultpair{Speedup}{$\tau$} & \resultpair{Speedup}{$\tau$} & \resultpair{Speedup}{$\tau$} & \resultpair{Speedup}{$\tau$} & \resultpair{Speedup}{$\tau$} \\
\midrule
 & DFlash2 & \resultpair{2.03$\times$}{3.46} & \resultpair{2.92$\times$}{4.89} & \resultpair{2.09$\times$}{3.56} & \resultpair{3.21$\times$}{5.41} & \resultpair{2.64$\times$}{4.48} & \resultpair{2.88$\times$}{4.88} \\
0 & DFlash2 w/ SWA & \resultpair{2.09$\times$}{3.25} & \resultpair{2.01$\times$}{3.15} & \resultpair{2.22$\times$}{3.41} & \resultpair{2.75$\times$}{4.31} & \resultpair{2.23$\times$}{3.66} & \resultpair{2.69$\times$}{4.41} \\
 & \method{} & \resultpair{{\bfseries\boldmath 2.30$\times$}}{3.60} & \resultpair{{\bfseries\boldmath 3.44$\times$}}{5.44} & \resultpair{{\bfseries\boldmath 2.41$\times$}}{3.77} & \resultpair{{\bfseries\boldmath 3.56$\times$}}{5.64} & \resultpair{{\bfseries\boldmath 2.70$\times$}}{4.49} & \resultpair{{\bfseries\boldmath 3.02$\times$}}{4.98} \\
\midrule
 & DFlash2 & \resultpair{1.88$\times$}{2.79} & \resultpair{2.71$\times$}{3.93} & \resultpair{1.86$\times$}{2.76} & \resultpair{2.97$\times$}{4.32} & \resultpair{2.58$\times$}{3.71} & \resultpair{2.92$\times$}{4.20} \\
1 & DFlash2 w/ SWA & \resultpair{1.95$\times$}{2.68} & \resultpair{2.21$\times$}{3.05} & \resultpair{1.94$\times$}{2.66} & \resultpair{2.81$\times$}{3.88} & \resultpair{2.34$\times$}{3.29} & \resultpair{2.70$\times$}{3.80} \\
 & \method{} & \resultpair{{\bfseries\boldmath 2.08$\times$}}{2.89} & \resultpair{{\bfseries\boldmath 3.08$\times$}}{4.28} & \resultpair{{\bfseries\boldmath 2.07$\times$}}{2.86} & \resultpair{{\bfseries\boldmath 3.34$\times$}}{4.63} & \resultpair{{\bfseries\boldmath 2.64$\times$}}{3.75} & \resultpair{{\bfseries\boldmath 2.99$\times$}}{4.24} \\
\bottomrule
\end{tabular}
\end{table}

%% file: sections/sliding-window.tex
\section{Comparison with Sliding-Window Attention}
\label{app:swa}
We train DFlash2 with sliding-window attention (SWA) from scratch on the same Qwen3.5-4B trajectories as \method{}.
SWA restricts all five layers to the latest 2,048 history tokens during training and inference.
With the same budget per KV head, \method{} can retrieve blocks anywhere in the prefix.

\subsection{Acceptance Length and Decode Speedup}
Table~\ref{tab:swa} compares all six workloads, and Table~\ref{tab:longbench-swa} breaks down LongBench~v2 by task.
At $T=0$, \method{} raises $\tau$ from 3.11 to 5.34 on RULER and from 4.40 to 5.62 on AgentLongBench.

\input{tables/swa}
\input{tables/longbench_swa}

Pooling all six workloads, \method{} improves decode throughput over sliding-window DFlash2 by 9.31\% at $T=0$ and 5.96\% at $T=1$.

\subsection{Throughput at Fixed Concurrency}
\begin{figure}[!ht]
\centering
\includegraphics[width=\textwidth]{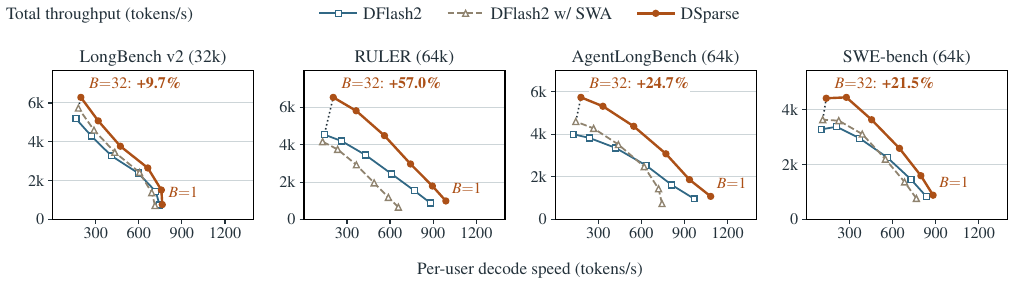}
\caption{Decode throughput on Qwen3.5-4B. Percentages show the gain over DFlash2 w/ SWA at 32 concurrent requests.}
\label{fig:swa-concurrency}
\end{figure}

SWA gives the lowest latency per proposal (\figref{fig:draft-latency-sweeps}).
On the same batches as in Section~\ref{sec:concurrency}, \method{} delivers higher decode throughput than SWA at every concurrency level on all four workloads (\figref{fig:swa-concurrency}).

%% file: tables/swa.tex
\begin{table}[!ht]
\caption{Single-request decode speedup over AR and acceptance length on Qwen3.5-4B.}
\label{tab:swa}
\centering\small\setlength{\tabcolsep}{6pt}
\begin{tabular}{@{}clcccccc@{}}
\toprule
 &  & \textbf{LongBench v2} & \textbf{RULER} & \textbf{MemAgent} & \textbf{ALB} & \textbf{BFCL-v3} & \textbf{SWE-bench} \\
\cmidrule(lr){3-3}\cmidrule(lr){4-4}\cmidrule(lr){5-5}\cmidrule(lr){6-6}\cmidrule(lr){7-7}\cmidrule(lr){8-8}
$T$ & Method & \resultpair{Speedup}{$\tau$} & \resultpair{Speedup}{$\tau$} & \resultpair{Speedup}{$\tau$} & \resultpair{Speedup}{$\tau$} & \resultpair{Speedup}{$\tau$} & \resultpair{Speedup}{$\tau$} \\
\midrule
 & DFlash2 & \resultpair{2.23$\times$}{3.45} & \resultpair{3.11$\times$}{4.83} & \resultpair{2.29$\times$}{3.53} & \resultpair{3.45$\times$}{5.34} & \resultpair{2.90$\times$}{4.47} & \resultpair{3.19$\times$}{4.91} \\
0 & DFlash2 w/ SWA & \resultpair{2.29$\times$}{3.26} & \resultpair{2.13$\times$}{3.11} & \resultpair{2.38$\times$}{3.36} & \resultpair{3.05$\times$}{4.40} & \resultpair{2.51$\times$}{3.72} & \resultpair{3.01$\times$}{4.46} \\
 & \method{} & \resultpair{{\bfseries\boldmath 2.46$\times$}}{3.60} & \resultpair{{\bfseries\boldmath 3.54$\times$}}{5.34} & \resultpair{{\bfseries\boldmath 2.53$\times$}}{3.69} & \resultpair{{\bfseries\boldmath 3.76$\times$}}{5.62} & \resultpair{{\bfseries\boldmath 2.93$\times$}}{4.48} & \resultpair{{\bfseries\boldmath 3.28$\times$}}{4.98} \\
\midrule
 & DFlash2 & \resultpair{1.84$\times$}{2.78} & \resultpair{2.59$\times$}{3.88} & \resultpair{1.82$\times$}{2.76} & \resultpair{2.81$\times$}{4.24} & \resultpair{2.58$\times$}{3.86} & \resultpair{2.87$\times$}{4.31} \\
1 & DFlash2 w/ SWA & \resultpair{1.92$\times$}{2.67} & \resultpair{2.19$\times$}{3.11} & \resultpair{1.93$\times$}{2.68} & \resultpair{2.73$\times$}{3.85} & \resultpair{2.36$\times$}{3.41} & \resultpair{2.72$\times$}{3.93} \\
 & \method{} & \resultpair{{\bfseries\boldmath 2.01$\times$}}{2.88} & \resultpair{{\bfseries\boldmath 2.91$\times$}}{4.25} & \resultpair{{\bfseries\boldmath 1.99$\times$}}{2.85} & \resultpair{{\bfseries\boldmath 3.03$\times$}}{4.43} & \resultpair{{\bfseries\boldmath 2.62$\times$}}{3.90} & \resultpair{{\bfseries\boldmath 2.91$\times$}}{4.33} \\
\bottomrule
\end{tabular}
\end{table}

%% file: tables/longbench_swa.tex
\begin{table}[!ht]
\caption{Sliding-window comparison by LongBench v2 task.}
\label{tab:longbench-swa}
\centering\small\setlength{\tabcolsep}{8pt}
\begin{tabular}{@{}clcccc@{}}
\toprule
 &  & \textbf{Multi-doc. QA} & \textbf{In-context learning} & \textbf{Code repository} & \textbf{Dialogue history} \\
\cmidrule(lr){3-3}\cmidrule(lr){4-4}\cmidrule(lr){5-5}\cmidrule(lr){6-6}
$T$ & Method & \resultpair{Speedup}{$\tau$} & \resultpair{Speedup}{$\tau$} & \resultpair{Speedup}{$\tau$} & \resultpair{Speedup}{$\tau$} \\
\midrule
 & DFlash2 & \resultpair{2.12$\times$}{3.27} & \resultpair{2.17$\times$}{3.35} & \resultpair{2.05$\times$}{3.17} & \resultpair{3.19$\times$}{4.95} \\
0 & DFlash2 w/ SWA & \resultpair{2.17$\times$}{3.07} & \resultpair{2.25$\times$}{3.15} & \resultpair{2.14$\times$}{3.02} & \resultpair{3.32$\times$}{4.80} \\
 & \method{} & \resultpair{{\bfseries\boldmath 2.32$\times$}}{3.39} & \resultpair{{\bfseries\boldmath 2.47$\times$}}{3.58} & \resultpair{{\bfseries\boldmath 2.26$\times$}}{3.29} & \resultpair{{\bfseries\boldmath 3.49$\times$}}{5.19} \\
\midrule
 & DFlash2 & \resultpair{1.77$\times$}{2.66} & \resultpair{1.76$\times$}{2.67} & \resultpair{1.66$\times$}{2.52} & \resultpair{2.51$\times$}{3.86} \\
1 & DFlash2 w/ SWA & \resultpair{1.83$\times$}{2.54} & \resultpair{1.84$\times$}{2.54} & \resultpair{1.78$\times$}{2.47} & \resultpair{2.63$\times$}{3.75} \\
 & \method{} & \resultpair{{\bfseries\boldmath 1.92$\times$}}{2.74} & \resultpair{{\bfseries\boldmath 1.98$\times$}}{2.81} & \resultpair{{\bfseries\boldmath 1.83$\times$}}{2.61} & \resultpair{{\bfseries\boldmath 2.70$\times$}}{3.97} \\
\bottomrule
\end{tabular}
\end{table}